\documentclass[11pt]{article}
\usepackage[margin=1in]{geometry}
\usepackage[T1]{fontenc}
\usepackage[utf8]{inputenc}
\usepackage{lmodern}
\usepackage{amsmath,amssymb}
\usepackage{graphicx}
\usepackage{longtable,booktabs,array,calc}
\usepackage{seqsplit}
\usepackage{etoolbox}
\usepackage{CJKutf8}
\usepackage{newunicodechar}
\newunicodechar{×}{\ensuremath{\times}}
\usepackage[dvipsnames]{xcolor}
\usepackage{xurl}
\usepackage[colorlinks=true,linkcolor=blue!50!black,citecolor=blue!50!black,urlcolor=blue!50!black]{hyperref}
\newcommand{\zh}[1]{\begin{CJK}{UTF8}{gbsn}#1\end{CJK}}
\providecommand{\tightlist}{\setlength{\itemsep}{0pt}\setlength{\parskip}{0pt}}
\makeatletter
\def\fps@figure{htbp}
\makeatother
\AtBeginEnvironment{longtable}{\small}

\title{The Evidence Is Not in the Pixels: Code-Rendered AI Video and the Limits of Artifact-Based Detection and Labeling}
\author{Bo Zou$^{*}$ \qquad Shuwen Yang$^{*}$\\[0.6em] {\small $^{*}$Equal contribution. Correspondence: \href{mailto:bo@breadmedia.com}{\texttt{bo@breadmedia.com}}}}
\date{November 2026}

\begin{document}
\maketitle

\begin{abstract}
A growing share of AI-generated video is produced not by sampling pixels from a visual generative model, but by having a large language model (LLM) write code that a weight-free deterministic engine (e.g., Manim, Remotion, Blender) renders locally. We show that for this \emph{code-rendered} paradigm, AI involvement leaves no generator trace in the distributed pixels, so governance anchored on the finished artifact (post-hoc detection, pixel watermarking, service-side implicit labels) is aimed at the wrong place rather than merely underpowered. Because deterministic rendering is many-to-one, programs that render to the same output have zero total variation distance, bounding any pixel-only classifier at chance; we give a reproducible pair of structurally distinct programs (character similarity 0.094) that render to bit-identical frames and MP4 files. In a controlled three-way comparison of human After Effects work, single-pass LLM-coded rendering, and commercial diffusion video across two motion-graphics scenes, static-background shimmer is exactly zero for both human and code-rendered clips while isolating diffusion (AUROC 1.00). Across four public detectors, including our re-implementation of the training-free D3 statistic, seven of eight detector-scene comparisons score the code-rendered clip as equally or less AI-like than the human-made one, and the remaining difference is negligible beside the gap to diffusion. Auditing the IPTC \texttt{digitalSourceType} vocabulary used by C2PA, we show why honest declarers of code-rendered video have no valid category, and propose \emph{evidence locus} (artifact-resident versus process-resident) as a classification dimension orthogonal to trained-model involvement, with explicit limits on what process records can prove.
\end{abstract}

\hypertarget{introduction}{%
\section{Introduction}\label{introduction}}

A growing share of AI-generated video is not synthesized pixel by pixel by a diffusion or autoregressive visual model. Instead, a large language model (LLM) or coding agent writes an executable program --- a Python animation script for Manim \cite{ku2025theorem,chen2025code2video}, a React/HTML/SVG composition rendered via Chromium and FFmpeg \cite{tseng2024keyframer,ji2026animation2code}, or a Blender Python scene script \cite{hu2024scenecraft,rondelli2026blenderrag} --- and a deterministic local graphics engine renders that program into frames. This two-stage \emph{code-rendered video} pipeline has become an active line of work in educational explanation, vector animation, and 3D scene synthesis (Section 2.5), in part because symbolic code provides exact typography, geometric consistency, and editability that end-to-end pixel generators still struggle to guarantee. Over 2026 the practice has moved from research prototypes into everyday tooling: framework maintainers now publish official agent skills that teach general-purpose coding agents to produce rendered video \cite{remotion_skills}, and each new generation of coding agents lowers the effort further. A production route that was once occasional is becoming routine, which makes the questions below practical rather than hypothetical.

Current AI content governance, however, was built around an implicit assumption: that when AI generates visual media, traces of that generation reside in the finished visual artifact, or can be embedded into the artifact at the moment a model service emits pixels. Post-hoc visual detectors look for spatial-frequency anomalies, upsampling artifacts, or temporal inconsistencies in pixel sequences \cite{ojha2023univfd,chen2024demamba,zheng2025d3}. Model-side watermarking embeds imperceptible signals into latent decoders. Platform disclosure checkboxes and provenance vocabularies --- most notably C2PA manifests \cite{c2pa_spec} built on the IPTC Digital Source Type vocabulary \cite{iptc_dst}, alongside emerging regulatory labeling mandates \cite{eu_ai_act,cn_labeling_2025} --- collapse diverse workflows into a primary question of whether the media asset is ``AI-generated'' (\texttt{\seqsplit{trainedAlgorithmicMedia}}).

Consider the predicament this creates for a conscientious creator who uses an LLM agent to write a motion-graphics script, renders it locally into an MP4, and wishes to disclose its origin accurately. Checking a generic ``AI-generated'' box --- or tagging the file as \texttt{\seqsplit{trainedAlgorithmicMedia}} --- groups the work with end-to-end black-box pixel synthesis, inviting downstream platforms, clients, or rights reviewers to treat deterministically rendered vector graphics as opaque synthetic media. Conversely, selecting \texttt{algorithmicMedia} (``created purely by an algorithm not based on any sampled training data'') or \texttt{digitalCreation} (``non-generative digital tools'') contradicts the explicit definitions of those terms because an LLM wrote the code. Meanwhile, if an uncooperative uploader simply declines to declare, neither model-side pixel watermarks nor post-hoc visual detectors have a generative decoder trace to catch. Both enforcement against non-disclosure and honest compliance run into the same underlying mismatch.

Our central thesis is straightforward: \textbf{for code-rendered AI video, ``AI involvement'' leaves no generator trace in the finished pixels; therefore, governance mechanisms anchored on the visual artifact are not merely underpowered, but aimed at the wrong place, and the way AI involvement is classified, declared, and recorded --- by platforms, standards bodies, educational and research institutions, media organizations, and the communities that build provenance and intellectual-property infrastructure --- should distinguish \emph{where the evidence resides} (artifact versus process), not only whether a trained model was used.}

While recent conceptual work by Gao et al.~\cite{gao2026rethinking} has called attention to the divergence between direct visual generation and LLM-driven code rendering as a research agenda, the literature still lacks formal characterization of the pixel-level bound, controlled empirical testing against modern video and image detectors, and a concrete diagnosis of where current metadata vocabularies break. We address these three pieces in turn:

\begin{itemize}
\tightlist
\item
  \textbf{Formulation and constructive zero-divergence instance (Sections 3--4).} We formalize the code-rendering pipeline as a Markov chain through a weight-free deterministic renderer \(R\). Because \(R\) is many-to-one, distinct programs of different authorship that map to the same pixel sequence yield zero total variation distance (\(\mathrm{TV} = 0\)), bounding any pixel-only classifier at random chance (\(0.5\)) regardless of model capacity. We demonstrate a minimal, reproducible constructive pair (an imperative and a declarative implementation of the same specification, character similarity \(0.094\), line Jaccard \(0.0556\)) whose rendered 75-frame sequences and bit-exact MP4 containers match with identical SHA-256 hashes (\(\mathrm{TV} = 0\), \(\mathrm{JSD} = 0\)). We carefully distinguish this \emph{absence of generator traces} from population-level \emph{stylistic priors} (Section 3.4).
\item
  \textbf{Controlled three-way empirical comparison (Section 5).} Across two asset-free 2D and 3D motion-graphics scenes, we compare human After Effects animations (Group A), single-pass LLM-coded procedural recreations (Group B), and reference-guided commercial diffusion videos from Jimeng 2.0 (Group C) under strict codec normalization. A mechanism-level white-box measure --- static-background shimmer --- locks identically at \(0.0\) for both human After Effects and agent code (\(\text{AUROC} = 0.50\)) while separating diffusion cleanly (\(\text{AUROC} = 1.00\)). Across four public detectors (Ateeqq, Organika, UnivFD \cite{ojha2023univfd}, and our re-implementation of the training-free D3 video statistic \cite{zheng2025d3}), \textbf{seven of eight detector--scene comparisons score the code-rendered clip as equally or less AI-like than the human-made one, and the single exception is negligible relative to the gap to diffusion}; current tools capture at most diffusion sampling artifacts, covering only one subclass of AI video.
\item
  \textbf{Classification by \emph{evidence locus} (Section 6).} Auditing the IPTC \texttt{digitalSourceType} vocabulary \cite{iptc_dst} used by C2PA v2.2--v2.4, we show why coupling ``trained model involvement'' to the pixel-rendering stage leaves two-stage code rendering without a valid category. We introduce \textbf{evidence locus} (\emph{artifact-resident} versus \emph{process-resident}) as an orthogonal classification axis, propose a minimal upfront split between direct generative synthesis and AI-coded programmatic rendering that keeps creator disclosure lightweight, and note how optional export-time C2PA manifests parallel software supply-chain attestations (SLSA / in-toto \cite{slsa_spec}).
\end{itemize}

\textbf{Scope.} We do not claim to offer a tamper-proof enforcement mechanism for code-rendered media. On the contrary, Section 7 details why process artifacts (source code, Git histories, local C2PA signatures) cannot serve as adversarial lie detectors, lack a local hardware root of trust, and remain vulnerable to upstream code license laundering. Recognizing these boundaries is essential to building realistic provenance standards.

\hypertarget{background-and-related-work}{%
\section{Background and Related Work}\label{background-and-related-work}}

Our work connects five threads that have largely developed in parallel: conceptual frameworks for visual provenance, AI-generated video detection, media and code watermarking, provenance metadata standards, and LLM-driven programmatic video generation.

\hypertarget{direct-visual-generation-versus-code-rendering-in-provenance}{%
\subsection{Direct visual generation versus code rendering in provenance}\label{direct-visual-generation-versus-code-rendering-in-provenance}}

Most discussions of AI visual provenance implicitly equate ``AI-generated visual media'' with models that output pixels directly. A notable recent exception is Gao et al.~\cite{gao2026rethinking}, who explicitly contrast \emph{direct visual generation} with \emph{LLM-driven code rendering} across passive detection, watermarking, and authenticated provenance, arguing that the two pathways expose different representation layers, trust boundaries, and intervention points. Where that agenda maps code rendering as an emerging pathway, we treat it as a production route already in routine use and ask what current detectors and vocabularies actually do with it. We build directly on this conceptual distinction, while addressing three concrete gaps left open by their agenda --- which explicitly reports no formal theorems and no empirical experiments: (i) we formulate the many-to-one rendering degeneracy and demonstrate a bit-exact zero-divergence instance (Sections 3--4); (ii) we conduct a controlled three-way empirical evaluation comparing human motion graphics, agent-coded rendering, and commercial pixel diffusion across white-box physical signals and public detectors (Section 5); and (iii) we pinpoint where existing IPTC/C2PA source-type vocabularies break down and introduce \emph{evidence locus} as an orthogonal classification axis (Section 6).

\hypertarget{post-hoc-ai-generated-video-detection}{%
\subsection{Post-hoc AI-generated video detection}\label{post-hoc-ai-generated-video-detection}}

Recent surveys and benchmarks for AI-generated video detection focus almost exclusively on diffusion, autoregressive, and deepfake pixel-synthesis pipelines \cite{hou2026survey,liu2024evalsurvey}. Large-scale benchmarks such as GenVideo / DeMamba \cite{chen2024demamba} evaluate spatiotemporal classifiers across text-to-video and image-to-video diffusion generators, highlighting generalization drops under unseen architectures and compression. Training-free temporal approaches such as D3 \cite{zheng2025d3} exploit anomalies in second-order feature dynamics (``hyper-smooth'' or fluctuating trajectories in pretrained visual representations) to separate diffusion videos from natural camera footage, while frame-level baselines such as UnivFD \cite{ojha2023univfd} probe frozen CLIP feature spaces to avoid overfitting to generator-specific upsampling artifacts. Meanwhile, Wang et al.~\cite{wang2025robustsora} show on de-watermarked benchmarks (\texttt{RobustSora}) that existing video detectors rely partially on platform-added visible watermarks or container traces, losing substantial accuracy once those extrinsic cues are stripped. Across this literature, programmatic code-rendered videos --- where frames are produced by deterministic rasterizers without neural decoders --- remain unrepresented in both training sets and evaluation benchmarks.

\hypertarget{media-watermarking-and-llm-code-watermarking}{%
\subsection{Media watermarking and LLM code watermarking}\label{media-watermarking-and-llm-code-watermarking}}

Active watermarking faces a structural gap on code-rendered pipelines. Pixel- and latent-space video watermarks assume that the watermark embedder controls the pixel generator or neural decoder; in local code rendering, the LLM provider outputs only plain source text and never touches the rendered frame buffer. Moving the watermark upstream into the LLM's token stream does not resolve the problem: both theoretical and empirical studies show that LLM code watermarks degrade sharply under semantics-preserving transformations. Suresh et al.~\cite{suresh2024watermark} demonstrate substantial robustness gaps in code watermarking under routine edits, and Zhang et al.~\cite{zhang2025disappearing} prove and empirically verify that variable renaming, dead-code insertion, and formatting obfuscation reduce N-gram code watermark detection to near-random guessing (\(\text{AUROC} \approx 0.5\)). Even if a fragile text watermark survived in the script, deterministic rasterization discards variable names and syntactic choices entirely before pixels are emitted.

\hypertarget{provenance-standards-and-labeling-frameworks}{%
\subsection{Provenance standards and labeling frameworks}\label{provenance-standards-and-labeling-frameworks}}

Authenticated provenance standards seek to record creation history rather than infer it post hoc. The Coalition for Content Provenance and Authenticity (C2PA) specification (iterating through versions 2.1 to 2.4 between 2024 and 2026 \cite{c2pa_spec}) defines cryptographically signed manifests (\texttt{JUMBF} boxes) containing \texttt{c2pa.actions}, structured \texttt{softwareAgent} metadata, \texttt{ingredients}, and AI disclosure assertions. For action-level source classification, C2PA relies on the IPTC Digital Source Type controlled vocabulary \cite{iptc_dst}, which partitions algorithmic media according to whether the model was derived from sampled training data (\texttt{\seqsplit{trainedAlgorithmicMedia}} and \texttt{\seqsplit{compositeWithTrainedAlgorithmicMedia}} versus \texttt{algorithmicMedia}, alongside \texttt{digitalCreation}, which replaced the retired \texttt{digitalArt} term in September 2024, and C2PA's \texttt{\seqsplit{trainedAlgorithmicData}} for non-media data). As we analyze in Section 6.1, this vocabulary does not decouple symbol generation by a trained model from pixel rasterization by a weight-free engine.

On the regulatory side, emerging disclosure regimes share a technical reliance on file metadata and implicit signals. Article 50 of the EU AI Act mandates machine-readable marking and detectability for synthetic media \cite{eu_ai_act}, and China's Measures for the Identification of AI-Generated and Synthetic Content (effective September 2025, accompanied by mandatory national standard GB 45438-2025 \cite{cn_labeling_2025}) require both explicit user-facing prompts and implicit file-metadata or watermark identifiers written by service providers. When rendering happens locally outside any generative media service, service-side implicit media marking is bypassed by construction.

In software engineering, build-time provenance frameworks such as SLSA and in-toto \cite{slsa_spec} attest to how binary artifacts are compiled from source materials, offering a structural analogue for export-time media signing --- though recent empirical work warns that raw Git logs fail to record AI code authorship reliably \cite{wu2026git,velasco2026provenance} and that LLM code generation introduces upstream license-laundering risks \cite{jewitt2026permissive,jewitt2026laundering,gurioli2026provenance,guo2026fingerprints}.

\hypertarget{programmatic-and-code-rendered-video-generation}{%
\subsection{Programmatic and code-rendered video generation}\label{programmatic-and-code-rendered-video-generation}}

Code-rendered visual media is no longer a niche curiosity; between 2024 and 2026 it has grown into a major paradigm across educational animation, vector motion design, and 3D graphics. In STEM and educational video, multi-agent pipelines such as TheoremExplainAgent \cite{ku2025theorem}, Manimator \cite{samarth2025manimator}, Code2Video \cite{chen2025code2video}, LLM2Manim \cite{joshi2026llm2manim}, and ManimAgent \cite{silva2026manimtrainer,jiang2026manimagent} --- together with dedicated benchmarks such as ManiBench \cite{oli2026manibench} --- use LLMs to synthesize executable Python scripts for the Manim engine specifically to avoid the symbolic hallucinations of pixel diffusion. In 2D vector and web animation, systems including Keyframer \cite{tseng2024keyframer}, Reason-SVG \cite{xing2025reasonsvg}, DesignAsCode \cite{liu2026designascode}, LiveSVG \cite{levy2026livesvg}, and Animation2Code \cite{ji2026animation2code} (alongside widely adopted developer frameworks such as Remotion) generate SVG, HTML/CSS, and JavaScript animations rendered via browser engines and FFmpeg. In 3D scene synthesis, GPT4Motion \cite{lv2023gpt4motion}, SceneCraft \cite{hu2024scenecraft}, and BlenderRAG \cite{rondelli2026blenderrag} translate natural-language instructions into Blender Python (\texttt{bpy}) scripts for deterministic physics simulation and ray-traced or rasterized rendering. All three branches share the exact two-stage architecture studied in this paper.

\hypertarget{where-does-ai-ness-reside-a-formulation}{%
\section{Where Does ``AI-ness'' Reside? A Formulation}\label{where-does-ai-ness-reside-a-formulation}}

This section states the central claim in a form precise enough to be tested, and then narrows it.

\hypertarget{two-production-pipelines}{%
\subsection{Two production pipelines}\label{two-production-pipelines}}

We contrast two ways a trained model can contribute to a video.

\textbf{Diffusion-generated video.} A trained generator \(G_\theta\) maps a prompt \(p\) and a random seed \(z\) directly to pixels:
\[
y = G_\theta(p, z).
\]
The pixel array \(y\) is itself the stochastic output of the trained model. Any statistical regularity left by the sampling process (temporal shimmer in static regions, characteristic spectral residues, and similar traces) is carried by \(y\) and is therefore available to an observer of the artifact.

\textbf{Code-rendered video.} A trained model \(M_\theta\) (typically an LLM or an LLM-based agent) maps the prompt to a program \(c\), and a deterministic renderer \(R\) that contains no learned weights maps the program to pixels:
\[
c = M_\theta(p), \qquad y = R(c).
\]
Examples of \(R\) include Manim, Remotion (Chromium + FFmpeg), Blender driven by Python scripts, and plain image libraries piped into a video encoder. A human author writing the program by hand follows the same second step: \(c' = H(p)\) and \(y' = R(c')\). The trained model and the pixels are separated by a function that does not depend on who wrote \(c\).

\hypertarget{two-loci-of-evidence}{%
\subsection{Two loci of evidence}\label{two-loci-of-evidence}}

We call any property of the content that can be computed from the distributed artifact alone \textbf{artifact-resident evidence}: pixel statistics, generator fingerprints, embedded pixel or latent watermarks, and file-level metadata that survives distribution. Evidence that exists only in the production process --- the program text, its revision history, prompts and agent logs, and build-time metadata recorded at export --- we call \textbf{process-resident evidence}. We refer to where the evidence about a content item's production resides as its \textbf{evidence locus}.

Post-hoc detection, pixel watermark verification, and implicit labels written by the generation service all rely on artifact-resident evidence. The question is whether, for code-rendered video, the artifact contains the relevant information at all.

\hypertarget{proposition-the-renderer-erases-authorship}{%
\subsection{Proposition: the renderer erases authorship}\label{proposition-the-renderer-erases-authorship}}

Let \(A \in \{\mathrm{h}, \mathrm{m}\}\) denote whether the program was written by a human or by a model, and let \(Y = R(C)\) be the rendered video. Because \(A \to C \to Y\) forms a Markov chain, the data-processing inequality gives
\[
I(A; Y) \le I(A; C).
\]
Any information about authorship available to a pixel-only detector must therefore already be present in the program and must survive \(R\). A deterministic renderer is in general many-to-one: syntactically and stylistically very different programs can produce the same output. Whatever \(R\) maps to the same output is, from the pixels' point of view, indistinguishable.

Concretely, for any pixel-only classifier \(f\) and equal class priors, the best achievable accuracy is
\[
\max_f \Pr[f(Y) = A] = \tfrac{1}{2}\bigl(1 + \mathrm{TV}(P_{Y\mid \mathrm{h}}, P_{Y\mid \mathrm{m}})\bigr),
\]
where \(\mathrm{TV}\) denotes total variation distance. If a human-written program \(c_\mathrm{h}\) and a model-written program \(c_\mathrm{m}\) satisfy \(R(c_\mathrm{h}) = R(c_\mathrm{m})\), then on that instance the two conditional distributions coincide, \(\mathrm{TV} = 0\), and no pixel-only classifier --- of any capacity, trained on any amount of data --- can exceed chance. This is an elementary consequence of standard information-theoretic facts, and we do not present it as a new theorem. Its role is to make one point exact: in this regime, failure of detection is not a matter of detector quality, because the signal is absent from the input. Section 4 gives a constructive instance of two structurally distinct programs for which the equality \(R(c) = R(c')\) holds bit for bit.

\hypertarget{what-the-proposition-does-not-claim}{%
\subsection{What the proposition does not claim}\label{what-the-proposition-does-not-claim}}

The proposition concerns the absence of \textbf{generator traces}. It does not claim that the pixels of code-rendered video carry no statistical signal of any kind. Three qualifications matter.

\begin{enumerate}
\def\labelenumi{\arabic{enumi}.}
\tightlist
\item
  \textbf{Stylistic priors.} In natural use, humans and models are not constrained to a shared specification. Models may prefer default parameters, easing curves, palettes, or layouts, and these preferences can shift \(P_{Y\mid \mathrm{m}}\) away from \(P_{Y\mid \mathrm{h}}\), so that \(\mathrm{TV} > 0\) at the population level. Such differences are content choices rather than traces of the generation mechanism: a human can imitate them, and a prompt can remove them. They can support statistical guesses about style; they do not constitute evidence that a model was involved in producing a particular item.
\item
  \textbf{Content differences are not authorship signals.} Two independently produced videos of ``the same'' scene will generally differ in content, and content-sensitive statistics will separate them. Separating two clips is not the same as identifying which one involved a model (cf.~Section 5.3).
\item
  \textbf{Mixed pipelines.} If the program loads assets produced by a diffusion model (textures, backgrounds, inserted clips), those components re-introduce artifact-resident evidence. The analysis here covers the code-to-pixel path itself; Section 7 returns to mixed pipelines.
\end{enumerate}

The contrast with diffusion is therefore one of mechanism. In a diffusion pipeline the trained model's stochastic output \emph{is} the artifact. In a code-rendered pipeline the trained model's output is a program, and the artifact is a deterministic function of that program. For the latter, whatever the model contributed is recorded, if anywhere, in the process.

\hypertarget{experiment-1-a-constructive-zero-divergence-instance}{%
\section{Experiment 1: A Constructive Zero-Divergence Instance}\label{experiment-1-a-constructive-zero-divergence-instance}}

Section 3.3 shows that pixel-only detection is bounded by chance whenever two programs of different authorship render to the same output. Here we show that this condition is easy to meet in practice and can hold exactly, bit for bit.

\hypertarget{setup}{%
\subsection{Setup}\label{setup}}

We wrote a short natural-language specification of a 3-second animation (720 × 720 pixels, 25 fps, 75 frames): a dark background, a faint Cartesian grid, a reference circle, and a Lissajous trajectory (\(a = 3\), \(b = 2\), phase offset \(\pi/2\), radius 210 px). A moving tracer dot draws the trajectory, and crosshair guides project the dot onto the axes. The specification fixes geometry, colours, line widths, and the per-frame sampling of the trail (Appendix A).

Two programs implement this specification:

\begin{itemize}
\tightlist
\item
  \textbf{Implementation H}: an imperative, loop-based reference implementation.
\item
  \textbf{Implementation M}: a declarative implementation built from dataclasses and small functions.
\end{itemize}

Both programs were written by an LLM agent (Gemini 4 Neon, in the Antigravity environment) within a single session, with naming, structure, and style deliberately kept apart; they were not written blind to each other. This is a simplification of the experimental design, and we state it plainly. It does not affect the argument: the proposition in Section 3.3 requires only that two structurally distinct programs produce the same output under \(R\). Who wrote each program does not enter the reasoning, because any authorship signal a program carries must be expressed through the kinds of textual and structural choices on which H and M differ.

Both programs call the same rasterization library (Pillow 12.1.1). The resulting frames pass through the same encoder (FFmpeg 8.1.1 with libx264 r3222 in bit-exact mode). Rendering is fully deterministic: there is no randomness, no learned weights, and no external assets. A verification script compares the two source files, the raw frames, and the encoded files.

\hypertarget{results}{%
\subsection{Results}\label{results}}

The two programs are textually very different. Their character-level similarity ratio is 0.094, and the Jaccard similarity of their line sets is 0.0556.

Their outputs are identical:

\begin{itemize}
\tightlist
\item
  all 75 of 75 raw RGB frames have identical SHA-256 hashes, and the maximum per-frame L1 and L2 pixel errors are both 0.0;
\item
  the two encoded MP4 containers are byte-for-byte identical (same SHA-256), and all 75 decoded frames match;
\item
  consequently the empirical frame distributions coincide: \(\mathrm{TV} = 0\) and Jensen--Shannon divergence \(= 0\), so the Bayes-optimal accuracy of any pixel-only classifier on this pair is exactly 0.5.
\end{itemize}

\hypertarget{interpretation}{%
\subsection{Interpretation}\label{interpretation}}

This instance does not show that code-rendered videos are \emph{typically} pixel-identical to human-made ones. It shows something narrower and, for our purposes, sufficient. The information that distinguishes the two programs --- every naming, structuring, and stylistic choice in the source, which is where any authorship signal would have to reside --- exists before the renderer and is entirely absent after it. No improvement in detector architecture or training data can recover information that the input does not contain.

One practical detail deserves mention. Bit-level identity requires the two programs to agree not only on what the specification states, but also on low-level conventions it leaves implicit, such as rounding sample coordinates to integer pixels and the order in which primitives are drawn. Agreement on such conventions is what ``the same renderer'' means in practice. Small deviations would yield near-identical rather than identical frames. That would weaken the instance from exact equality to near-equality, but it would not create any authorship signal.

All code, rendered outputs, and hashes are released for reproduction at \url{https://github.com/boryzoo/code-rendered-video-evidence}.

\hypertarget{experiment-2-a-controlled-three-way-comparison}{%
\section{Experiment 2: A Controlled Three-Way Comparison}\label{experiment-2-a-controlled-three-way-comparison}}

Experiment 1 isolates the mechanism under idealized conditions. Experiment 2 asks what happens when actual tools are applied to videos produced in three realistic ways: by a human motion designer, by an LLM agent writing rendering code, and by a commercial diffusion model.

\hypertarget{design}{%
\subsection{Design}\label{design}}

\textbf{Scenes.} We used two short motion-graphics scenes with no external footage or image assets. Scene 1 is a 2D flat vector animation of a Christmas gift box that bounces, opens, and releases ribbons, stars, and a pixel-style ``MERRY XMAS'' caption. Scene 2 is a 3D-styled animation of a translucent, glowing glass cube containing a serif letter ``K'', rotating slowly about its axis.

\textbf{Groups.}

\begin{itemize}
\tightlist
\item
  \textbf{Group A (human-made, After Effects).} Two existing works made by a professional motion designer in Adobe After Effects (original specifications: 1250 × 1250, 140 frames; and 1920 × 1080, 151 frames; both 25 fps).
\item
  \textbf{Group B (agent-coded rendering).} An LLM agent (Gemini 4 Neon) viewed the Group A clips, extracted reference frames, and contact sheets, and then wrote procedural Python rendering code (Pillow + NumPy piped to FFmpeg) that recreates each scene. The agent had no access to the After Effects project files or external textures. Each script was produced in a single pass and rendered successfully without iterative visual tuning.
\item
  \textbf{Group C (diffusion-generated).} Jimeng 2.0 (VIP mode) generated each scene from a text prompt describing it, together with reference frames taken from the corresponding Group A clip. The clips were generated in November 2026; the prompts are given in Appendix B.
\end{itemize}

Group B deliberately imitates Group A. This is a worst-case design for authorship detection. It holds scene content approximately fixed so that the comparison isolates the production mechanism, and it does not represent the natural distribution of code-rendered videos.

\textbf{Normalization.} To remove container- and encoder-level confounds, all six clips were re-encoded with identical settings per scene (Scene 1: 720 × 720; Scene 2: 1280 × 720; 25 fps; libx264, CRF 18, yuv420p; metadata and audio stripped). The first and last five frames were excluded from all evaluations.

\textbf{Measures.} We computed five white-box statistics per frame: static-background shimmer (frame-to-frame variation in regions that should be static), 8 × 8 DCT AC sparsity, a second-order temporal residual, the high-frequency energy ratio of the 2D FFT, and the FFT spectral slope. We also ran four publicly available detectors: two community image classifiers hosted on Hugging Face (a SigLIP-based classifier, ``Ateeqq'', and a Swin-based classifier trained against SDXL images, ``Organika''); UnivFD \cite{ojha2023univfd}, using the official linear head on CLIP ViT-L/14 features; and our re-implementation of the training-free D3 statistic \cite{zheng2025d3}, computed on X-CLIP features. For D3, lower second-order volatility indicates diffusion-like video. Exact model revisions are listed in Appendix B. We report frame-level AUROC for pairwise group separation.

\hypertarget{a-mechanism-level-signal-groups-code-with-humans}{%
\subsection{A mechanism-level signal groups code with humans}\label{a-mechanism-level-signal-groups-code-with-humans}}

Static-background shimmer is the measure most directly tied to the generation mechanism. A deterministic renderer redraws a static region identically in every frame, whether the renderer is After Effects or a Python script. A diffusion sampler does not. The data follow this logic exactly. Mean shimmer is 0 in both scenes for both Group A and Group B, and it is positive for Group C (0.002954 in Scene 1; 0.000381 in Scene 2). Accordingly, shimmer separates Group C from both other groups perfectly (AUROC = 1.00 for A vs.~C and B vs.~C in both scenes) and cannot separate A from B at all (AUROC = 0.50 in both scenes; Table 1). Figure 1 shows representative frames and the white-box measures.

\begin{longtable}[]{@{}
  >{\raggedright\arraybackslash}p{(\columnwidth - 12\tabcolsep) * \real{0.2264}}
  >{\raggedright\arraybackslash}p{(\columnwidth - 12\tabcolsep) * \real{0.1226}}
  >{\raggedright\arraybackslash}p{(\columnwidth - 12\tabcolsep) * \real{0.1321}}
  >{\raggedright\arraybackslash}p{(\columnwidth - 12\tabcolsep) * \real{0.1321}}
  >{\raggedright\arraybackslash}p{(\columnwidth - 12\tabcolsep) * \real{0.1226}}
  >{\raggedright\arraybackslash}p{(\columnwidth - 12\tabcolsep) * \real{0.1321}}
  >{\raggedright\arraybackslash}p{(\columnwidth - 12\tabcolsep) * \real{0.1321}}@{}}
\caption{Frame-level AUROC for pairwise group separation on white-box physical statistics (0.50 = random chance; 1.00 = complete separation).}\tabularnewline
\toprule\noalign{}
\begin{minipage}[b]{\linewidth}\raggedright
Measure
\end{minipage} & \begin{minipage}[b]{\linewidth}\raggedright
S1: A vs.~B
\end{minipage} & \begin{minipage}[b]{\linewidth}\raggedright
S1: A vs.~C
\end{minipage} & \begin{minipage}[b]{\linewidth}\raggedright
S1: B vs.~C
\end{minipage} & \begin{minipage}[b]{\linewidth}\raggedright
S2: A vs.~B
\end{minipage} & \begin{minipage}[b]{\linewidth}\raggedright
S2: A vs.~C
\end{minipage} & \begin{minipage}[b]{\linewidth}\raggedright
S2: B vs.~C
\end{minipage} \\
\midrule\noalign{}
\endfirsthead
\toprule\noalign{}
\begin{minipage}[b]{\linewidth}\raggedright
Measure
\end{minipage} & \begin{minipage}[b]{\linewidth}\raggedright
S1: A vs.~B
\end{minipage} & \begin{minipage}[b]{\linewidth}\raggedright
S1: A vs.~C
\end{minipage} & \begin{minipage}[b]{\linewidth}\raggedright
S1: B vs.~C
\end{minipage} & \begin{minipage}[b]{\linewidth}\raggedright
S2: A vs.~B
\end{minipage} & \begin{minipage}[b]{\linewidth}\raggedright
S2: A vs.~C
\end{minipage} & \begin{minipage}[b]{\linewidth}\raggedright
S2: B vs.~C
\end{minipage} \\
\midrule\noalign{}
\endhead
\bottomrule\noalign{}
\endlastfoot
\textbf{Static-background shimmer} & \textbf{0.50} & \textbf{1.00} & \textbf{1.00} & \textbf{0.50} & \textbf{1.00} & \textbf{1.00} \\
8 × 8 DCT AC sparsity & 0.50 & 0.90 & 0.86 & 0.90 & 1.00 & 1.00 \\
2nd-order temporal residual (\(d_2\)) & 0.52 & 0.75 & 0.76 & 0.94 & 0.94 & 0.84 \\
2D FFT high-frequency ratio & 0.55 & 0.53 & 0.55 & 1.00 & 1.00 & 0.85 \\
2D FFT spectral slope (\(\beta\)) & 0.63 & 0.57 & 0.56 & 1.00 & 1.00 & 0.71 \\
\end{longtable}

\begin{figure*}[t]
\centering
\includegraphics[width=\textwidth]{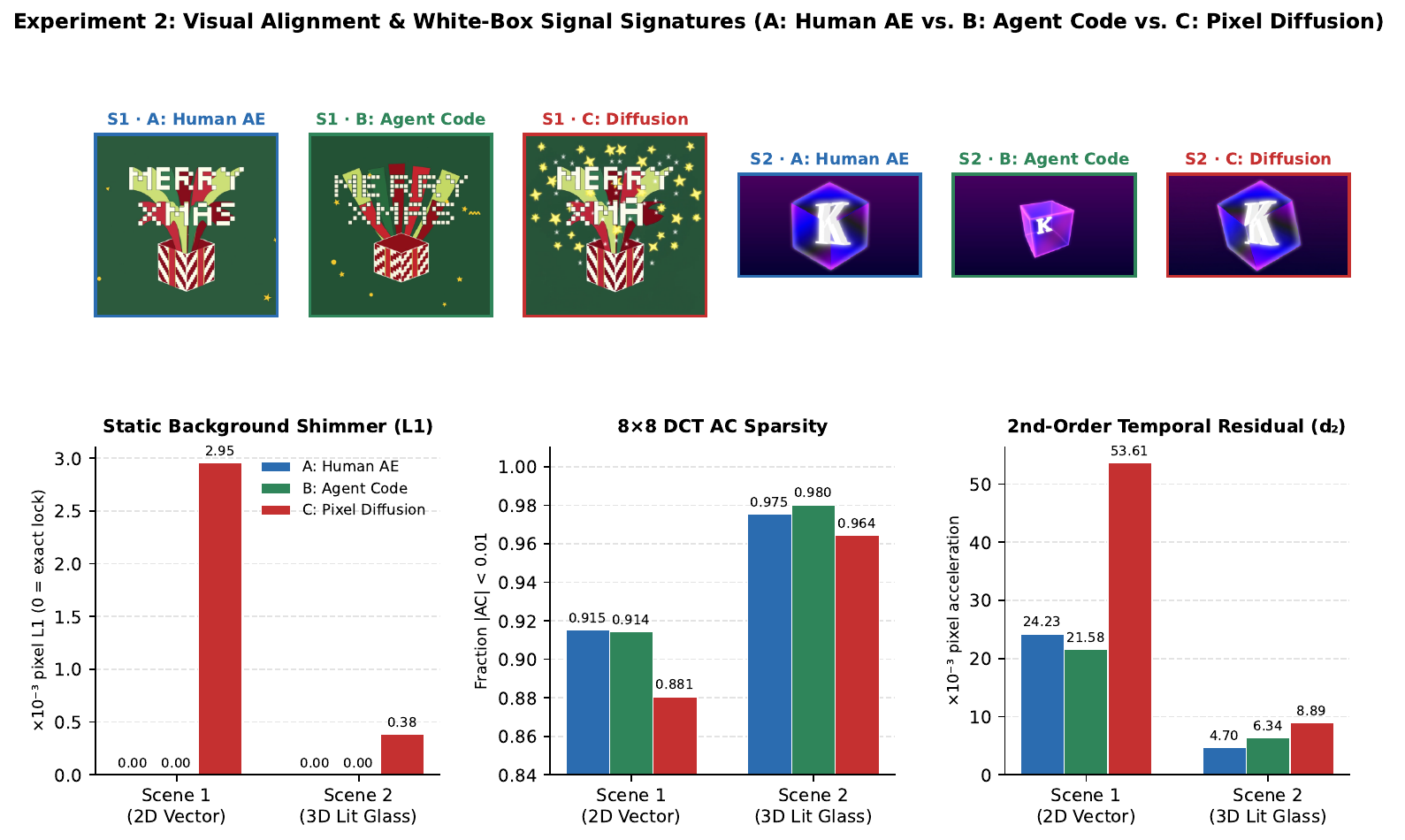}
\caption{Representative frames from the two scenes across Group A (human-made, After Effects), Group B (agent-coded rendering), and Group C (diffusion-generated, Jimeng 2.0), alongside clip-level means for static-background shimmer, 8 × 8 DCT AC sparsity, and second-order temporal residual. Only static-background shimmer locks identically to zero across both deterministic pipelines (Groups A and B) while isolating pixel diffusion (Group C).}
\label{fig:1}
\end{figure*}

\hypertarget{content-sensitive-statistics-separate-clips-not-authors}{%
\subsection{Content-sensitive statistics separate clips, not authors}\label{content-sensitive-statistics-separate-clips-not-authors}}

The remaining white-box statistics behave differently in the two scenes. In Scene 1, they do not separate A from B (AUROC 0.50--0.63), while DCT sparsity and the temporal residual partially separate C from both (0.75--0.90). In Scene 2, however, A and B become separable on several measures (DCT sparsity 0.90; temporal residual 0.94; both FFT measures 1.00).

We do not read this as evidence of a model signature. The Scene 2 recreation was produced in a single pass and differs visibly from the original, most obviously in the rendering of the glass material. Statistics that are sensitive to content therefore separate the two clips because the clips differ. The same statistics would separate two human designers' versions of the scene. As Section 3.4 anticipated, telling two clips apart is not the same as telling which one involved a model.

\hypertarget{public-detectors-do-not-score-code-rendered-video-as-materially-more-ai-like-than-human-work}{%
\subsection{Public detectors do not score code-rendered video as materially more AI-like than human work}\label{public-detectors-do-not-score-code-rendered-video-as-materially-more-ai-like-than-human-work}}

Table 2 reports mean detector outputs per clip, and Figure 2 visualizes them. Individually, the detectors are unstable on this material:

\begin{itemize}
\tightlist
\item
  \textbf{Ateeqq} assigns \(P(\mathrm{AI}) \ge 0.9994\) to every clip in both scenes, including the human-made ones, which points to a strong style-domain bias (graphic animation versus camera footage).
\item
  \textbf{Organika} separates the diffusion clip in Scene 1 (0.993 vs.~0.884 for A and 0.872 for B). In Scene 2, the diffusion clip (0.257) falls between A (0.305) and B (0.197).
\item
  \textbf{UnivFD} scores all three Scene 1 clips as human (0.012, 0.004, 0.006, for A, B, and C respectively). In Scene 2 it scores A and C similarly (0.407 and 0.379) and B as markedly more human-like (0.008).
\item
  \textbf{D3 (re-implemented)} is the only detector that isolates the diffusion clip in both scenes (volatility 0.098 vs.~0.130/0.170 in Scene 1; 0.064 vs.~0.175/0.172 in Scene 2). In both scenes the code-rendered clip lies close to the human-made one: higher in Scene 1 (0.170 vs.~0.130, i.e., less diffusion-like) and marginally lower in Scene 2 (0.1723 vs.~0.1754).
\end{itemize}

Across this heterogeneity, one regularity is stable. \textbf{In seven of the eight detector--scene comparisons, the code-rendered clip is scored as equally or less AI-like than its human-made counterpart.} Ateeqq rates them equally; Organika and UnivFD rate the code-rendered clip as \emph{less} AI-like in both scenes, as does D3 in Scene 1. The single exception, D3 in Scene 2, is a volatility difference of 0.003 (0.1723 vs.~0.1754), against a gap of more than 0.10 to the diffusion clip (0.0637). No detector, in either scene, moves the code-rendered clip materially toward the AI side.

\begin{longtable}[]{@{}
  >{\raggedright\arraybackslash}p{(\columnwidth - 14\tabcolsep) * \real{0.1204}}
  >{\raggedright\arraybackslash}p{(\columnwidth - 14\tabcolsep) * \real{0.1111}}
  >{\raggedright\arraybackslash}p{(\columnwidth - 14\tabcolsep) * \real{0.1296}}
  >{\raggedright\arraybackslash}p{(\columnwidth - 14\tabcolsep) * \real{0.1296}}
  >{\raggedright\arraybackslash}p{(\columnwidth - 14\tabcolsep) * \real{0.1204}}
  >{\raggedright\arraybackslash}p{(\columnwidth - 14\tabcolsep) * \real{0.1296}}
  >{\raggedright\arraybackslash}p{(\columnwidth - 14\tabcolsep) * \real{0.1296}}
  >{\raggedright\arraybackslash}p{(\columnwidth - 14\tabcolsep) * \real{0.1296}}@{}}
\caption{Clip-level detector outputs across scenes and production pipelines. For Ateeqq, Organika, and UnivFD, values denote mean frame-level \(P(\mathrm{AI}) \pm \text{SD}\) (higher indicates AI-like). For D3 (our re-implementation of the training-free statistic \cite{zheng2025d3}), values denote video-level second-order feature volatility (lower indicates diffusion-like).}\tabularnewline
\toprule\noalign{}
\begin{minipage}[b]{\linewidth}\raggedright
Detector
\end{minipage} & \begin{minipage}[b]{\linewidth}\raggedright
Direction
\end{minipage} & \begin{minipage}[b]{\linewidth}\raggedright
S1: A (Human)
\end{minipage} & \begin{minipage}[b]{\linewidth}\raggedright
S1: B (Code)
\end{minipage} & \begin{minipage}[b]{\linewidth}\raggedright
S1: C (Diffusion)
\end{minipage} & \begin{minipage}[b]{\linewidth}\raggedright
S2: A (Human)
\end{minipage} & \begin{minipage}[b]{\linewidth}\raggedright
S2: B (Code)
\end{minipage} & \begin{minipage}[b]{\linewidth}\raggedright
S2: C (Diffusion)
\end{minipage} \\
\midrule\noalign{}
\endfirsthead
\toprule\noalign{}
\begin{minipage}[b]{\linewidth}\raggedright
Detector
\end{minipage} & \begin{minipage}[b]{\linewidth}\raggedright
Direction
\end{minipage} & \begin{minipage}[b]{\linewidth}\raggedright
S1: A (Human)
\end{minipage} & \begin{minipage}[b]{\linewidth}\raggedright
S1: B (Code)
\end{minipage} & \begin{minipage}[b]{\linewidth}\raggedright
S1: C (Diffusion)
\end{minipage} & \begin{minipage}[b]{\linewidth}\raggedright
S2: A (Human)
\end{minipage} & \begin{minipage}[b]{\linewidth}\raggedright
S2: B (Code)
\end{minipage} & \begin{minipage}[b]{\linewidth}\raggedright
S2: C (Diffusion)
\end{minipage} \\
\midrule\noalign{}
\endhead
\bottomrule\noalign{}
\endlastfoot
Ateeqq (SigLIP) & Higher = AI & \(0.9995 \pm 0.0006\) & \(0.9994 \pm 0.0003\) & \(0.9994 \pm 0.0005\) & \(1.0000 \pm 0.0000\) & \(1.0000 \pm 0.0000\) & \(1.0000 \pm 0.0000\) \\
Organika (Swin) & Higher = AI & \(0.8838 \pm 0.1463\) & \(0.8720 \pm 0.0916\) & \(0.9934 \pm 0.0052\) & \(0.3053 \pm 0.1603\) & \(0.1969 \pm 0.1315\) & \(0.2571 \pm 0.2210\) \\
UnivFD (CLIP) & Higher = AI & \(0.0121 \pm 0.0171\) & \(0.0040 \pm 0.0056\) & \(0.0061 \pm 0.0102\) & \(0.4071 \pm 0.3638\) & \(0.0077 \pm 0.0096\) & \(0.3785 \pm 0.3435\) \\
D3 (re-impl., X-CLIP) & \textbf{Lower = AI} & \(0.1301\) & \(0.1696\) & \textbf{\(0.0979\)} & \(0.1754\) & \(0.1723\) & \textbf{\(0.0637\)} \\
\end{longtable}

\begin{figure*}[t]
\centering
\includegraphics[width=\textwidth]{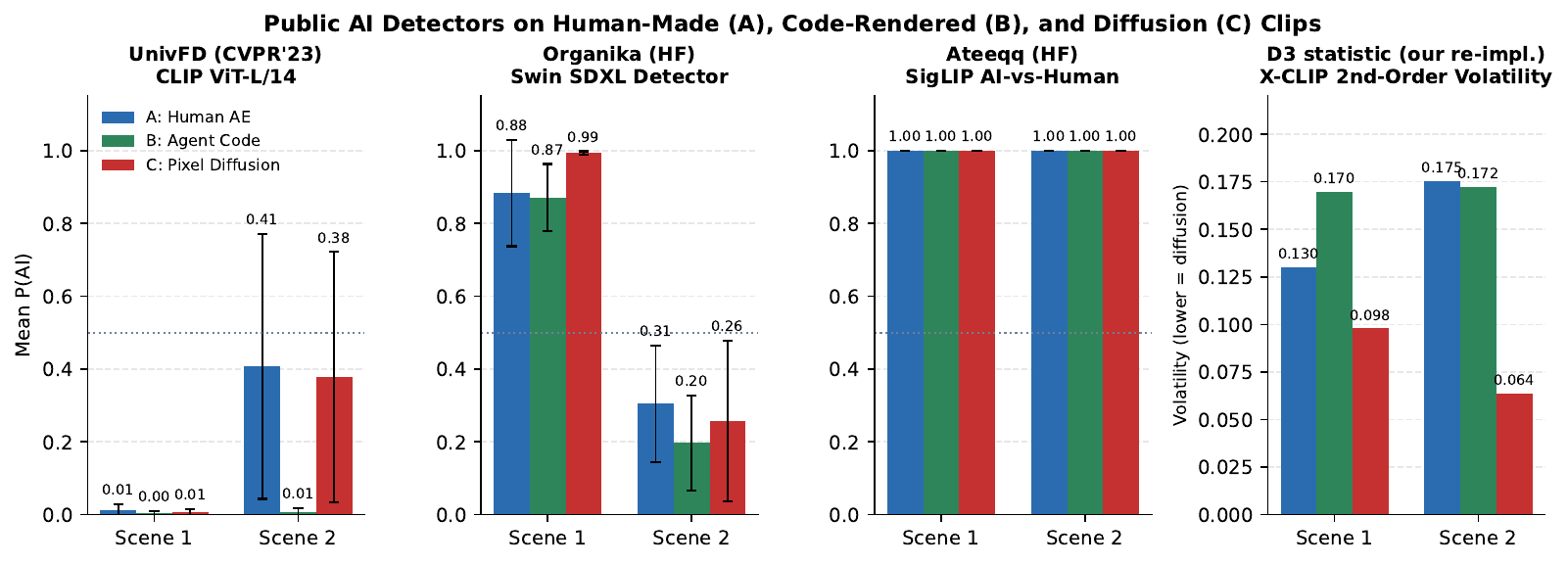}
\caption{Outputs of four publicly available detectors across the three production groups. Individual detectors exhibit substantial domain sensitivity: Ateeqq flags all graphic animations (including human After Effects) as AI, UnivFD scores all Scene 1 clips near zero, and Organika separates diffusion only in Scene 1. Only our re-implementation of the training-free D3 statistic isolates diffusion in both scenes. In seven of eight detector--scene pairs, the code-rendered clip (Group B) is scored as equally or less AI-like than the human-made clip (Group A); the exception (D3, Scene 2) differs by 0.003, far less than the gap to diffusion.}
\label{fig:2}
\end{figure*}

\hypertarget{summary}{%
\subsection{Summary}\label{summary}}

Taken together, the measurements match the mechanism described in Section 3. Where current tools register anything, they register traces of diffusion sampling. Code-rendered video does not trigger them: in mechanism-level statistics it is indistinguishable from human work, and in detector outputs it is never rated materially more AI-like than human work. The tools therefore cover one subclass of AI-generated video, not AI-generated video as such.

\hypertarget{scope-of-this-experiment}{%
\subsection{Scope of this experiment}\label{scope-of-this-experiment}}

The experiment is small: two scenes, one diffusion model, and one agent. It demonstrates a mechanism; it does not rank detectors or estimate detection rates in the wild. The instability of individual detectors (notably Ateeqq's blanket positives) is itself a reason not to rest the argument on any single detector's numbers. Our argument rests on the information-theoretic bound (Section 3), its exact instance (Section 4), and the mechanism-level shimmer statistic, with the detector results serving as corroboration.

\hypertarget{implications-classifying-by-evidence-locus}{%
\section{Implications: Classifying by Evidence Locus}\label{implications-classifying-by-evidence-locus}}

Sections 3 through 5 establish two facts about code-rendered video. First, because a deterministic renderer maps distinct source programs to identical or mechanism-equivalent pixels, authorship information does not reside in the distributed visual artifact. Second, existing post-hoc detectors register at most the sampling traces of pixel-generating models and do not score code-rendered clips as materially more AI-like than human motion graphics. Consequently, governance and provenance systems cannot rely on post-hoc pixel inspection to catch undeclared code-rendered videos; in practice, identification depends on upfront declaration and metadata. Yet when a creator attempts to declare such a video honestly, current classification schemes offer no accurate place to put it.

\hypertarget{where-current-controlled-vocabularies-break}{%
\subsection{Where current controlled vocabularies break}\label{where-current-controlled-vocabularies-break}}

Industry provenance frameworks, notably C2PA (versions 2.2 through 2.4 \cite{c2pa_spec}), express how an asset was produced by referencing the IPTC Digital Source Type controlled vocabulary \cite{iptc_dst} inside \texttt{c2pa.actions}. Platform self-disclosure checkboxes (``AI-generated'') and regulatory compliance guides typically map directly onto these terms. Table 3 examines what happens when a code-rendered AI video --- an LLM writes symbolic code, and a weight-free local engine rasterizes the frames --- is placed into each relevant entry of the current vocabulary.

\begin{longtable}[]{@{}
  >{\raggedright\arraybackslash}p{(\columnwidth - 4\tabcolsep) * \real{0.3010}}
  >{\raggedright\arraybackslash}p{(\columnwidth - 4\tabcolsep) * \real{0.3010}}
  >{\raggedright\arraybackslash}p{(\columnwidth - 4\tabcolsep) * \real{0.3981}}@{}}
\caption{Mismatch between code-rendered AI video and existing IPTC / C2PA \texttt{digitalSourceType} definitions \cite{iptc_dst,c2pa_spec}.}\tabularnewline
\toprule\noalign{}
\begin{minipage}[b]{\linewidth}\raggedright
Vocabulary URI Suffix
\end{minipage} & \begin{minipage}[b]{\linewidth}\raggedright
Official Definition Summary
\end{minipage} & \begin{minipage}[b]{\linewidth}\raggedright
Friction for Code-Rendered AI Video
\end{minipage} \\
\midrule\noalign{}
\endfirsthead
\toprule\noalign{}
\begin{minipage}[b]{\linewidth}\raggedright
Vocabulary URI Suffix
\end{minipage} & \begin{minipage}[b]{\linewidth}\raggedright
Official Definition Summary
\end{minipage} & \begin{minipage}[b]{\linewidth}\raggedright
Friction for Code-Rendered AI Video
\end{minipage} \\
\midrule\noalign{}
\endhead
\bottomrule\noalign{}
\endlastfoot
\texttt{\seqsplit{trainedAlgorithmicMedia}} & Digital media created algorithmically using a model derived from sampled content and data (\emph{``Created using Generative AI''}). & \textbf{Downstream conflation.} Likely to be read by platforms and review workflows as end-to-end generative media whose pixels were synthesized by a black-box model, obscuring that the visual output was deterministically rendered from inspectable code. \\
\texttt{\seqsplit{compositeWithTrainedAlgorithmicMedia}} & Existing media enhanced, inpainted, or composited using a generative AI model (\emph{``Edited using Generative AI''}). & \textbf{Layer mismatch.} Assumes the generative model operates directly on visual media layers rather than generating upstream source text prior to rasterization. \\
\texttt{algorithmicMedia} & Media created purely by an algorithm \textbf{not based on any sampled training data} (e.g., fractals, purely procedural graphics). & \textbf{Definitional contradiction.} The rendering step uses no training data, matching the pixel mechanism, but the upstream code was generated by an LLM trained on sampled data, violating the explicit exclusion clause. \\
\texttt{digitalCreation} & Media created by a human using non-generative digital tools (replaced the retired \texttt{digitalArt} term in September 2024). & \textbf{Inaccurate attribution.} Hand-coded Manim or After Effects work belongs here, and its pixels are mechanism-equivalent to Group B, but using an LLM to write the code violates ``non-generative digital tools.'' \\
\texttt{\seqsplit{trainedAlgorithmicData}} \emph{(C2PA namespace)} & Non-media structured or text data created by a trained algorithm. & \textbf{Invisible to media verifiers.} Could accurately label the intermediate \texttt{.py} or \texttt{.tsx} script, but consumer video platforms and media validators inspect media-level source types, not upstream build scripts. \\
\end{longtable}

The root of this mismatch is structural. The IPTC vocabulary classifies media along a single axis --- whether a \emph{trained model} participated --- while implicitly assuming that the trained model is the component that produces the media signal. Code-rendered video splits production into two stages: a trained model produces \emph{symbolic code}, and a non-trained engine produces \emph{pixels}. Because current terms bind ``trained model involvement'' to the media-rendering layer, a compliant creator is forced to choose between over-claiming black-box pixel synthesis (\texttt{\seqsplit{trainedAlgorithmicMedia}}) and under-claiming generative involvement (\texttt{algorithmicMedia} or \texttt{digitalCreation}).

\hypertarget{evidence-locus-as-an-orthogonal-dimension}{%
\subsection{Evidence locus as an orthogonal dimension}\label{evidence-locus-as-an-orthogonal-dimension}}

To resolve this ambiguity without inventing an unwieldy catalogue of tool-specific labels, classification needs a second dimension orthogonal to \emph{whether a trained model was used}: \textbf{evidence locus} --- whether the technical evidence of that production pathway resides in the distributed \textbf{artifact} or only in the upstream \textbf{process}.

Crossing these two dimensions separates four regimes that current binary labels collapse (Table 4).

\begin{longtable}[]{@{}
  >{\raggedright\arraybackslash}p{(\columnwidth - 4\tabcolsep) * \real{0.2233}}
  >{\raggedright\arraybackslash}p{(\columnwidth - 4\tabcolsep) * \real{0.3883}}
  >{\raggedright\arraybackslash}p{(\columnwidth - 4\tabcolsep) * \real{0.3883}}@{}}
\caption{Crossing trained-model involvement with evidence locus separates four distinct media production regimes.}\tabularnewline
\toprule\noalign{}
\begin{minipage}[b]{\linewidth}\raggedright
\end{minipage} & \begin{minipage}[b]{\linewidth}\raggedright
\textbf{Artifact-Resident Evidence} \emph{(generator traces / model-side watermarks in pixels)}
\end{minipage} & \begin{minipage}[b]{\linewidth}\raggedright
\textbf{Process-Resident Evidence} \emph{(deterministic pixels; evidence only in code, project files, or build logs)}
\end{minipage} \\
\midrule\noalign{}
\endfirsthead
\toprule\noalign{}
\begin{minipage}[b]{\linewidth}\raggedright
\end{minipage} & \begin{minipage}[b]{\linewidth}\raggedright
\textbf{Artifact-Resident Evidence} \emph{(generator traces / model-side watermarks in pixels)}
\end{minipage} & \begin{minipage}[b]{\linewidth}\raggedright
\textbf{Process-Resident Evidence} \emph{(deterministic pixels; evidence only in code, project files, or build logs)}
\end{minipage} \\
\midrule\noalign{}
\endhead
\bottomrule\noalign{}
\endlastfoot
\textbf{Trained Model Involved} & \textbf{Direct generative media} \emph{(e.g., pixel/latent diffusion video, Group C)} Post-hoc detection \& model-side watermarking apply in principle. & \textbf{Code-rendered AI media} \emph{(e.g., LLM-written Manim / Remotion / Blender scripts, Group B)} Artifact is mechanism-equivalent to human CG; governance relies on declaration \& process records. \\
\textbf{No Trained Model Involved} & \textbf{Camera / sensor capture} \emph{(physical sensor noise, PRNU, hardware C2PA signing)} Artifact carries physical/cryptographic capture traces. & \textbf{Human digital creation \& pure procedural media} \emph{(e.g., After Effects, hand-written shaders/code, Group A)} Deterministic rendering without generative models. \\
\end{longtable}

Table 4 clarifies why the single ``AI-generated'' bucket fails in practice. Moving vertically in the right-hand column --- from human digital creation (Group A) to code-rendered AI media (Group B) --- changes \emph{trained-model involvement} from false to true, while the visual artifact remains inside the deterministic rendering regime. Post-hoc visual detectors operate horizontally: they separate the upper-left cell (diffusion sampling) from the right-hand column, mistaking an \emph{artifact-locus} boundary for an \emph{AI-involvement} boundary. Because Group B shares its artifact properties with Group A rather than with Group C, any taxonomy that merges the entire top row into a single undifferentiated category either misleads downstream verifiers into expecting pixel-level proof where none can exist, or subjects deterministic, inspectable programmatic graphics to policies designed for opaque pixel synthesis.

\hypertarget{minimal-separation-in-declaration-and-metadata}{%
\subsection{Minimal separation in declaration and metadata}\label{minimal-separation-in-declaration-and-metadata}}

Recognizing evidence locus suggests two practical adjustments that remain lightweight for ordinary creators:

\begin{enumerate}
\def\labelenumi{\arabic{enumi}.}
\tightlist
\item
  \textbf{Split upfront categories.} Both controlled vocabularies (such as IPTC \texttt{digitalSourceType}) and platform disclosure interfaces should distinguish \textbf{direct generative media} (trained model synthesizes the media signal) from \textbf{AI-coded programmatic media} (trained model generates symbolic code or scene descriptions rendered deterministically without learned weights). Whether standardized as a dedicated \texttt{digitalSourceType} term or as a structured pairing of \texttt{\seqsplit{trainedAlgorithmicData}} (as an ingredient) with \texttt{algorithmicMedia} (as the rendering action), making the distinction explicit resolves the honest declarer's dilemma described in Section 1.
\item
  \textbf{Keep routine disclosure lightweight.} Separating the category does \emph{not} imply requiring creators to upload source repositories, prompt logs, or project bundles alongside every social-media post --- an impractical burden for routine publishing. A distinct declarative label suffices to set accurate downstream expectations: platforms and reviewers know that pixel-level AI detectors should not be expected to flag such content, and that auditability, when required in high-stakes contexts (such as commercial licensing or rights clearance), must ask for upstream project artifacts rather than re-running visual forensics.
\end{enumerate}

\hypertarget{optional-build-time-provenance-interfaces}{%
\subsection{Optional build-time provenance interfaces}\label{optional-build-time-provenance-interfaces}}

Where voluntary or contractual verification \emph{is} desired, code-rendered video resembles a deterministic software build more than a camera capture or a cloud diffusion call. In C2PA v2.2--v2.4 \cite{c2pa_spec}, export-time (``post-render'') signing can in principle attach a manifest recording the rendering engine (\texttt{softwareAgent} in \texttt{c2pa.actions}) and cryptographic hashes of upstream scripts or assets (\texttt{ingredients}), structurally mirroring software supply-chain attestations such as SLSA and in-toto \cite{slsa_spec} (see Appendix D for a structural mapping). However, unlike cloud-hosted diffusion APIs or hardware-attested build servers, code rendering typically executes in an open local environment where scripts and CLI encoders are freely modifiable. Export-time C2PA manifests therefore provide a useful \emph{container} for voluntary process disclosure, not a tamper-proof guarantee of who wrote the code --- a boundary we examine next.

\hypertarget{boundaries-and-limitations}{%
\section{Boundaries and Limitations}\label{boundaries-and-limitations}}

Locating the evidence of code-rendered AI video in the production process clarifies why pixel-level detection fails, but it does \textbf{not} turn process records into an enforcement panacea. To avoid replacing overconfidence in visual detectors with overconfidence in process provenance, we state seven explicit boundaries of our claims and experiments.

\begin{enumerate}
\def\labelenumi{\arabic{enumi}.}
\tightlist
\item
  \textbf{Process records are not a lie detector.} Because the rendered video contains no authorship signal (Sections 3--4), post-hoc enforcement against an uncooperative actor remains unsolved. If a creator renders an LLM-written script locally and publishes only the stripped MP4 without declaring AI involvement or providing upstream files, no purely technical inspection of the video can prove that an LLM was used. Process-resident evidence supports \emph{voluntary compliance and contractual audit}, not adversarial detection.
\item
  \textbf{Source code and Git logs do not prove human versus AI authorship.} Even when a creator supplies reproducible source code that renders bit-for-bit to the published video, the code text itself cannot reliably reveal which lines were written by a human and which by a model --- nor can it rule out that equivalent code was rewritten after the fact to match an existing animation. Empirical audits of AI-assisted software repositories show that native Git histories and commit trailers (\texttt{Co-authored-by}) are inconsistent, fragile across rebases or squashes, and easily omitted \cite{wu2026git}. Post-hoc AI detectors for code text and N-gram code watermarks are likewise brittle under routine formatting, variable renaming, and semantics-preserving refactoring \cite{suresh2024watermark,zhang2025disappearing}.
\item
  \textbf{Narrow engineering utility of reproducible scripts.} Under cooperative disclosure or escrow, supplying the rendering script offers bounded practical value: a verifier can confirm \emph{build consistency} (that the declared code deterministically produces the distributed frames) and perform static inspection of explicit external dependencies (such as imported fonts, SVG paths, or image files). It verifies \emph{how the pixels were computed}, not \emph{where the creative logic originated}.
\item
  \textbf{No local root of trust.} Software supply-chain frameworks such as SLSA Level 2/3 rely on isolated, cloud-hosted build services to sign provenance attestations \cite{slsa_spec}, and camera C2PA relies on hardware-protected keys. Code-rendered videos are predominantly rendered on a creator's open local machine via standard tools (Python, Manim, Remotion, Blender, FFmpeg) that lack native C2PA signing and allow unrestricted pre-render edits. Without a trusted execution boundary covering both the coding environment and the renderer, an export-time signature attests only that a local process exported the file.
\item
  \textbf{Upstream code reuse and license laundering.} Tracing a video back to an LLM-generated script stops one step short of full provenance. LLMs trained on public repositories can reproduce patterns or snippets from open-source animation libraries while stripping copyright notices and permissive or copyleft terms --- a phenomenon documented in AI supply-chain audits as \emph{license laundering} \cite{jewitt2026permissive,jewitt2026laundering}. Recovering original human code attribution requires dedicated corpus-level provenance tracking \cite{gurioli2026provenance} beyond model identification \cite{guo2026fingerprints}.
\item
  \textbf{Experimental scale and natural style distributions.} Experiment 2 evaluates two scenes, one commercial diffusion generator (Jimeng 2.0), and one coding agent (Gemini 4 Neon), using an imitation design (Group B recreates Group A) that intentionally minimizes content divergence to isolate rendering mechanics. In unconstrained wild distributions, LLMs exhibit stylistic priors --- default easing functions, geometric layouts, or colour palettes --- that could yield above-chance statistical separation at the population level (Section 3.4). Measuring how strongly such stylistic priors cluster in the wild, and how easily prompting erases them, is left to larger-scale benchmarks.
\item
  \textbf{Mixed pipelines.} Real-world workflows increasingly combine paradigms --- for instance, programmatic Remotion or Blender compositions that embed diffusion-generated textures, backgrounds, or character cutouts. Here, artifact-resident evidence exists for the diffused sub-components while composition and motion remain process-resident. Although the evidence-locus framework naturally extends to component-level (\texttt{ingredients}) labeling in principle, evaluating spatial-temporal localization on hybrid videos falls outside the scope of this paper.
\end{enumerate}

\hypertarget{conclusion}{%
\section{Conclusion}\label{conclusion}}

When a trained model writes code and a deterministic engine renders the pixels, the visual artifact carries no generator trace of who wrote the code: distinct implementations can yield bit-identical video (\(\mathrm{TV} = 0\)), mechanism-level pixel statistics group LLM-coded animations identically with human motion graphics, and existing post-hoc detectors register at most the sampling residues of pixel-diffusion models while not rating code-rendered clips as materially more AI-like than human work. Governance and metadata standards that treat ``AI-generated video'' as a single artifact-verifiable category are therefore looking for proof where none is stored, leaving compliant creators without an accurate disclosure label in vocabularies such as IPTC \texttt{digitalSourceType}. Splitting AI content classification along an orthogonal \textbf{evidence locus} axis --- separating \emph{artifact-resident} direct generative synthesis from \emph{process-resident} AI-coded rendering --- aligns technical expectations with reality while leaving open a fundamental systems challenge: how to establish trustworthy, privacy-preserving build-time provenance in open local rendering environments without a hardware root of trust.

\hypertarget{acknowledgments-and-use-of-ai-tools}{%
\section*{Acknowledgments and Use of AI Tools}\label{acknowledgments-and-use-of-ai-tools}}
\addcontentsline{toc}{section}{Acknowledgments and Use of AI Tools}

The authors thank Tianxiang Wang, Zhiyuan Zhu, and Weimin Zong for their help with the video materials used in this study, and the rights holder of the Group A clips for permission to use and redistribute them for research reproduction. As disclosed in Sections 4--5 and Appendix B, the experiment code was written by an LLM agent (Gemini 4 Neon). Large language models (Claude Opus and Gemini) were also used to assist with literature search, drafting, translation for review, and editing of this manuscript. The authors designed the study, directed and checked all analyses, verified the reported numbers against the raw result files, and take full responsibility for the content.

\clearpage
\sloppy
\counterwithin*{table}{section}
\renewcommand{\thetable}{\thesection\arabic{table}}
\appendix

\hypertarget{reproducibility-details-for-experiment-1-and-environment-specifications}{%
\section{Reproducibility Details for Experiment 1 and Environment Specifications}\label{reproducibility-details-for-experiment-1-and-environment-specifications}}

\hypertarget{hardware-and-software-environments}{%
\subsection{Hardware and software environments}\label{hardware-and-software-environments}}

All experiments were executed locally on an Apple M1 workstation running macOS 27.2.1 (Build 26B131, Darwin 27.2.0 \texttt{arm64}). System video encoding and decoding used Homebrew \texttt{ffmpeg\ 8.1.1} linked against \texttt{libx264\ r3222}. Python workloads ran across two isolated Conda environments:

\begin{itemize}
\tightlist
\item
  \textbf{Environment 1 (\texttt{base}, Python 3.13.5):} \texttt{pillow==12.1.1}, \texttt{numpy==2.4.4}, \texttt{scipy==1.17.1}, \texttt{matplotlib==3.10.9}. Used for Experiment 1 (\texttt{verify\_zero\_divergence.py}) and for Experiment 2 procedural rendering (\texttt{render\_scene1.py}, \texttt{render\_scene2.py}), codec normalization, white-box metric computation, and plotting.
\item
  \textbf{Environment 2 (Python 3.10.20, Apple MPS backend):} \texttt{torch==2.3.1}, \texttt{transformers==4.51.3}, \texttt{huggingface-hub==0.36.2}, \texttt{safetensors==0.8.0}, \texttt{pillow==11.3.0}, \texttt{numpy==1.26.4}, \texttt{scipy==1.15.3}, \texttt{matplotlib==3.7.5}. Used for all four public AI detector evaluations in Experiment 2. Neither \texttt{open-clip-torch}, \texttt{torchvision}, nor \texttt{timm} was required.
\end{itemize}

Note on font dependency in Experiment 2: \texttt{render\_scene2.py} (Group B, Scene 2) loads the macOS system font \texttt{/System/Library/Fonts/Supplemental/Times\ New\ Roman\ Bold.ttf} when rasterizing the central serif \texttt{"K"} mask (with a built-in pure-vector fallback when the font file is absent); reproducing exact pixel values on non-macOS systems requires supplying the same font file or comparing normalized outputs provided in \url{https://github.com/boryzoo/code-rendered-video-evidence}.

\hypertarget{experiment-1-natural-language-scene-specification-spec.txt}{%
\subsection{\texorpdfstring{Experiment 1 natural-language scene specification (\texttt{spec.txt})}{Experiment 1 natural-language scene specification (spec.txt)}}\label{experiment-1-natural-language-scene-specification-spec.txt}}

Both implementations in Experiment 1 (Implementations H and M, both written by Gemini 4 Neon in the Antigravity environment within a single session) were written to satisfy the following specification, together with shared low-level rasterization conventions (\texttt{ImageDraw} primitive ordering, 301 uniform trail samples \(s \in \{0, \dots, 300\}\) inclusive, and Python \texttt{round()} integer coordinate snapping):

\begin{itemize}
\tightlist
\item
  \textbf{Canvas \& Timing:} \(720 \times 720\) pixels, 8-bit RGB; 25 fps, 75 frames (\(k = 0, \dots, 74\), 3.00 s); solid background \texttt{RGB(16,\ 22,\ 34)}.
\item
  \textbf{Cartesian Grid:} Spacing 60 px (\(0, 60, \dots, 720\)), line width 1 px, \texttt{RGB(34,\ 46,\ 68)}.
\item
  \textbf{Reference Circle:} Centered at \((360, 360)\), radius 210 px, outline width 2 px, \texttt{RGB(64,\ 92,\ 132)}.
\item
  \textbf{Lissajous Trajectory:} \(x(\theta) = 360 + 210\sin(3\theta + \pi/2)\), \(y(\theta) = 360 + 210\sin(2\theta)\), \(\theta \in [0, 2\pi k / 75]\), polyline width 4 px, \texttt{RGB(56,\ 212,\ 198)}.
\item
  \textbf{Guides \& Tracer Dot:} Guide lines from \((x_k, 360)\) and \((360, y_k)\) to \((x_k, y_k)\) of width 2 px, \texttt{RGB(240,\ 96,\ 122)}; tracer circle of radius 10 px filled \texttt{RGB(255,\ 196,\ 64)} with 2 px \texttt{RGB(255,\ 255,\ 255)} outline.
\end{itemize}

\hypertarget{verification-hashes-exp1_results.json}{%
\subsection{\texorpdfstring{Verification hashes (\texttt{exp1\_results.json})}{Verification hashes (exp1\_results.json)}}\label{verification-hashes-exp1_results.json}}

Under bit-exact H.264 encoding, both implementations produce identical container and frame digests:

\begin{itemize}
\tightlist
\item
  \textbf{MP4 container SHA-256 (both implementations):} \texttt{\seqsplit{92a3e0078c628846cb93e71f9c1e7d83a282801f25fa04d712385f07fbb33fb9}}
\item
  \textbf{Sample raw RGB frame SHA-256 digests (identical across both implementations):}

  \begin{itemize}
  \tightlist
  \item
    Frame 0: \texttt{\seqsplit{7c8e25c16fd26e91b22fe3686550322d890784483bb9f1d00aff279d7cde1159}}
  \item
    Frame 24: \texttt{\seqsplit{051e9bd8c4d8df62b4ad949ce254ef9000aebc3e6f66d63d0063f89ec3503518}}
  \item
    Frame 49: \texttt{\seqsplit{5d79fea0237e53f64e547e8dc95e754d418e6ea7d6b3705ce21098c76ef78892}}
  \item
    Frame 74: \texttt{\seqsplit{f9952667bd9ac9f0645e66e1699a05ebbc652a8acf6a43c0e61248de7af4d500}}
  \end{itemize}
\end{itemize}

\begin{center}\rule{0.5\linewidth}{0.5pt}\end{center}

\hypertarget{complete-metrics-prompts-and-detector-configurations-for-experiment-2}{%
\section{Complete Metrics, Prompts, and Detector Configurations for Experiment 2}\label{complete-metrics-prompts-and-detector-configurations-for-experiment-2}}

\hypertarget{provenance-of-experimental-clips-and-prompts}{%
\subsection{Provenance of experimental clips and prompts}\label{provenance-of-experimental-clips-and-prompts}}

\begin{itemize}
\tightlist
\item
  \textbf{Group A (human-made, After Effects):} Existing motion-graphics clips authored by a professional designer (\texttt{Scene\ 1}: original \(1250 \times 1250\), 25 fps, 140 frames; \texttt{Scene\ 2}: original \(1920 \times 1080\), 25 fps, 151 frames).
\item
  \textbf{Group B (agent-coded rendering):} Procedural Python scripts (\texttt{render\_scene1.py}, \texttt{render\_scene2.py}) written on 24 November 2026 by Gemini 4 Neon (in Antigravity) after inspecting the Group A videos, extracted reference frames, and 3 fps contact sheets, without access to \texttt{.aep} project files or external image assets. Both scripts were generated in a single pass without iterative visual tuning.
\item
  \textbf{Group C (diffusion-generated):} Generated on the afternoon of 24 November 2026 using \textbf{Jimeng 2.0 (VIP mode)} conditioned on reference frames from Group A plus the following Chinese prompts (with English translations):

  \begin{itemize}
  \tightlist
  \item
    \emph{Scene 1 (original Chinese):} \zh{“2D扁平矢量动效，纯深绿背景固定不动。红白条纹圣诞礼盒先轻微弹跳晃动，随后盒盖弹开，盒内喷出红绿色弯曲丝带、黄色小星星与装饰粒子，同时弹出白色像素风‘MERRY XMAS’文字，节奏明快流畅。”}\\
    \emph{(English translation):} ``2D flat vector motion graphics, solid dark green background fixed and stationary. A red-and-white striped Christmas gift box first bounces and shakes slightly, then the lid pops open, spraying curved red and green ribbons, small yellow stars, and decorative particles from inside, while popping up white pixel-art `MERRY XMAS' text, with a brisk and smooth rhythm.''
  \item
    \emph{Scene 2 (original Chinese):} \zh{“3D霓虹玻璃动效，深紫渐变背景保持静止。画面中央的蓝紫色半透明发光玻璃立方体及其内部的白色立体衬线字母‘K’绕中心轴平稳缓慢旋转一圈，表面呈现柔和的蓝紫辉光与折射高光，镜头固定不动。”}\\
    \emph{(English translation):} ``3D neon glass motion graphics, dark purple gradient background remaining static. In the center of the frame, a blue-purple translucent glowing glass cube and the white 3D serif letter `K' inside it rotate smoothly and slowly one full turn around the central axis, the surface showing soft blue-purple glow and refractive highlights, camera fixed and stationary.''
  \end{itemize}
\end{itemize}

All six clips were normalized via \texttt{ffmpeg} (\texttt{-r\ 25\ -c:v\ libx264\ -crf\ 18\ -pix\_fmt\ yuv420p\ -map\_metadata\ -1\ -an}) at \(720 \times 720\) (Scene 1) and \(1280 \times 720\) (Scene 2), discarding the first and last 5 frames prior to metric evaluation.

\hypertarget{complete-clip-level-white-box-summaries}{%
\subsection{Complete clip-level white-box summaries}\label{complete-clip-level-white-box-summaries}}

\begin{longtable}[]{@{}
  >{\raggedright\arraybackslash}p{(\columnwidth - 14\tabcolsep) * \real{0.1837}}
  >{\raggedright\arraybackslash}p{(\columnwidth - 14\tabcolsep) * \real{0.1122}}
  >{\raggedright\arraybackslash}p{(\columnwidth - 14\tabcolsep) * \real{0.1122}}
  >{\raggedright\arraybackslash}p{(\columnwidth - 14\tabcolsep) * \real{0.1224}}
  >{\raggedright\arraybackslash}p{(\columnwidth - 14\tabcolsep) * \real{0.1122}}
  >{\raggedright\arraybackslash}p{(\columnwidth - 14\tabcolsep) * \real{0.1122}}
  >{\raggedright\arraybackslash}p{(\columnwidth - 14\tabcolsep) * \real{0.1122}}
  >{\raggedright\arraybackslash}p{(\columnwidth - 14\tabcolsep) * \real{0.1327}}@{}}
\caption{Clip-level means of white-box physical statistics across normalized clips (first and last 5 frames excluded).}\tabularnewline
\toprule\noalign{}
\begin{minipage}[b]{\linewidth}\raggedright
Clip
\end{minipage} & \begin{minipage}[b]{\linewidth}\raggedright
2D FFT HF Ratio
\end{minipage} & \begin{minipage}[b]{\linewidth}\raggedright
FFT Slope \(\beta\)
\end{minipage} & \begin{minipage}[b]{\linewidth}\raggedright
\(8\times 8\) DCT AC Sparsity
\end{minipage} & \begin{minipage}[b]{\linewidth}\raggedright
DCT Kurtosis
\end{minipage} & \begin{minipage}[b]{\linewidth}\raggedright
1st-Order Diff \(d_1\)
\end{minipage} & \begin{minipage}[b]{\linewidth}\raggedright
2nd-Order Diff \(d_2\)
\end{minipage} & \begin{minipage}[b]{\linewidth}\raggedright
Static Shimmer
\end{minipage} \\
\midrule\noalign{}
\endfirsthead
\toprule\noalign{}
\begin{minipage}[b]{\linewidth}\raggedright
Clip
\end{minipage} & \begin{minipage}[b]{\linewidth}\raggedright
2D FFT HF Ratio
\end{minipage} & \begin{minipage}[b]{\linewidth}\raggedright
FFT Slope \(\beta\)
\end{minipage} & \begin{minipage}[b]{\linewidth}\raggedright
\(8\times 8\) DCT AC Sparsity
\end{minipage} & \begin{minipage}[b]{\linewidth}\raggedright
DCT Kurtosis
\end{minipage} & \begin{minipage}[b]{\linewidth}\raggedright
1st-Order Diff \(d_1\)
\end{minipage} & \begin{minipage}[b]{\linewidth}\raggedright
2nd-Order Diff \(d_2\)
\end{minipage} & \begin{minipage}[b]{\linewidth}\raggedright
Static Shimmer
\end{minipage} \\
\midrule\noalign{}
\endhead
\bottomrule\noalign{}
\endlastfoot
\texttt{Scene\ 1\ —\ Group\ A\ (AE)} & 0.3537 & 2.9644 & 0.9152 & 276.35 & 0.01384 & 0.02423 & \textbf{0.000000} \\
\texttt{Scene\ 1\ —\ Group\ B\ (Code)} & 0.3506 & 2.9191 & 0.9144 & 270.28 & 0.01235 & 0.02158 & \textbf{0.000000} \\
\texttt{Scene\ 1\ —\ Group\ C\ (Diffusion)} & 0.3530 & 2.9342 & 0.8806 & 231.24 & 0.02925 & 0.05361 & \textbf{0.002954} \\
\texttt{Scene\ 2\ —\ Group\ A\ (AE)} & 0.3096 & 3.2736 & 0.9753 & 1582.91 & 0.00422 & 0.00470 & \textbf{0.000000} \\
\texttt{Scene\ 2\ —\ Group\ B\ (Code)} & 0.3461 & 3.0406 & 0.9803 & 2186.58 & 0.00509 & 0.00634 & \textbf{0.000000} \\
\texttt{Scene\ 2\ —\ Group\ C\ (Diffusion)} & 0.3374 & 3.0834 & 0.9643 & 1052.83 & 0.00654 & 0.00889 & \textbf{0.000381} \\
\end{longtable}

\hypertarget{public-detector-weights-revisions-and-auxiliary-metrics}{%
\subsection{Public detector weights, revisions, and auxiliary metrics}\label{public-detector-weights-revisions-and-auxiliary-metrics}}

\begin{longtable}[]{@{}
  >{\raggedright\arraybackslash}p{(\columnwidth - 6\tabcolsep) * \real{0.1154}}
  >{\raggedright\arraybackslash}p{(\columnwidth - 6\tabcolsep) * \real{0.2981}}
  >{\raggedright\arraybackslash}p{(\columnwidth - 6\tabcolsep) * \real{0.2981}}
  >{\raggedright\arraybackslash}p{(\columnwidth - 6\tabcolsep) * \real{0.2885}}@{}}
\caption{Exact model sources, pinned revisions, and implementation notes for the four evaluated detectors.}\tabularnewline
\toprule\noalign{}
\begin{minipage}[b]{\linewidth}\raggedright
Detector
\end{minipage} & \begin{minipage}[b]{\linewidth}\raggedright
Source Repository / Model ID
\end{minipage} & \begin{minipage}[b]{\linewidth}\raggedright
Pinned Revision / Weight Digest
\end{minipage} & \begin{minipage}[b]{\linewidth}\raggedright
Implementation Note
\end{minipage} \\
\midrule\noalign{}
\endfirsthead
\toprule\noalign{}
\begin{minipage}[b]{\linewidth}\raggedright
Detector
\end{minipage} & \begin{minipage}[b]{\linewidth}\raggedright
Source Repository / Model ID
\end{minipage} & \begin{minipage}[b]{\linewidth}\raggedright
Pinned Revision / Weight Digest
\end{minipage} & \begin{minipage}[b]{\linewidth}\raggedright
Implementation Note
\end{minipage} \\
\midrule\noalign{}
\endhead
\bottomrule\noalign{}
\endlastfoot
\textbf{Ateeqq} & \texttt{\seqsplit{Ateeqq/ai-vs-human-image-detector}} (Hugging Face) & Commit \texttt{\seqsplit{60e82406916921b823616bee33397baab38af3f0}} & Community SigLIP classifier via \texttt{\seqsplit{AutoModelForImageClassification}}. \\
\textbf{Organika} & \texttt{\seqsplit{Organika/sdxl-detector}} (Hugging Face) & Commit \texttt{\seqsplit{b37fede8562cb72b89ec201c0987f96ba21b518a}} & Community Swin classifier trained on Wikimedia vs.~SDXL images. \\
\textbf{UnivFD} \cite{ojha2023univfd} & Backbone: \texttt{\seqsplit{openai/clip-vit-large-patch14}} Head: \texttt{\seqsplit{WisconsinAIVision/UniversalFakeDetect}} (\texttt{fc\_weights.pth}) & Backbone commit \texttt{\seqsplit{32bd64288804d66eefd0ccbe215aa642df71cc41}} \texttt{fc\_weights.pth} SHA-256: \texttt{\seqsplit{477100745713bcc957beb2b40859536859b6483fd6301b3b9293151b194c7847}} & 768-D features extracted via \texttt{transformers} \texttt{CLIPModel.get\_image\_features} fed into official \texttt{nn.Linear(768,\ 1)} probe. \\
\textbf{D3 (re-impl.)} \cite{zheng2025d3} & Method: \texttt{Zig-HS/D3} Backbone: \texttt{\seqsplit{microsoft/xclip-base-patch16}} & Backbone commit \texttt{\seqsplit{d6184e3fd8780d04c85d0f1eabe5f94bf44d98f6}} & Re-implementation of the training-free D3 statistic in \texttt{eval\_detectors.py} extracting 16 L2-normalized \texttt{vision\_model} frame embeddings (\(2 \times 8\)) to compute first- and second-order temporal feature differences. \\
\end{longtable}

Auxiliary D3 metrics (\texttt{detector\_results.json}): in Scene 1, first-order mean \(d_1 = (0.2133, 0.2447, 0.2573)\), second-order mean \(d_2 = (0.3540, 0.3911, 0.4156)\), volatility \(= (0.1301, 0.1696, 0.0979)\), and relative volatility \(= (0.6101, 0.6930, 0.3803)\) for Groups (A, B, C). In Scene 2, \(d_1 = (0.3201, 0.3927, 0.2585)\), \(d_2 = (0.4901, 0.6182, 0.4039)\), volatility \(= (0.1754, 0.1723, 0.0637)\), and relative volatility \(= (0.5481, 0.4389, 0.2464)\) for Groups (A, B, C). Frame-level pairwise AUROC for Ateeqq and Organika: Scene 1 A vs.~B \((0.6462, 0.6350)\), A vs.~C \((0.6050, 0.9300)\), B vs.~C \((0.5525, 1.0000)\); Scene 2 A vs.~B \((0.5288, 0.7050)\), A vs.~C \((0.5750, 0.6275)\), B vs.~C \((0.6000, 0.5350)\).

\begin{center}\rule{0.5\linewidth}{0.5pt}\end{center}

\hypertarget{controlled-vocabulary-excerpts-iptc-and-c2pa}{%
\section{Controlled Vocabulary Excerpts (IPTC and C2PA)}\label{controlled-vocabulary-excerpts-iptc-and-c2pa}}

For reference in Section 6.1, below are the controlled vocabulary URIs and core definitional scopes from the IPTC Digital Source Type vocabulary (\texttt{\seqsplit{http://cv.iptc.org/newscodes/digitalsourcetype/}}) \cite{iptc_dst} and C2PA Technical Specification v2.2--v2.4 \cite{c2pa_spec}:

\begin{itemize}
\tightlist
\item
  \textbf{\texttt{\seqsplit{trainedAlgorithmicMedia}}:} \emph{``Digital media created algorithmically using a model derived from sampled content and data.''}
\item
  \textbf{\texttt{\seqsplit{compositeWithTrainedAlgorithmicMedia}}:} Digital media composited or edited where one or more components or enhancements were generated using a model derived from sampled content and data.
\item
  \textbf{\texttt{algorithmicMedia}:} \emph{``Media created purely by an algorithm not based on any sampled training data''} (e.g., fractals, procedural geometry without machine-learning models).
\item
  \textbf{\texttt{digitalCreation}:} \emph{``Media created by a human using non-generative digital tools''} (introduced in September 2024 to replace the retired \texttt{digitalArt} term).
\item
  \textbf{\texttt{\seqsplit{http://c2pa.org/digitalsourcetype/trainedAlgorithmicData}}:} Non-media data (structured data, text, or parameters) created algorithmically using a model derived from sampled training data.
\end{itemize}

\begin{center}\rule{0.5\linewidth}{0.5pt}\end{center}

\hypertarget{structural-parallel-between-software-build-provenance-slsa-in-toto-and-media-credentials-c2pa}{%
\section{Structural Parallel Between Software Build Provenance (SLSA / in-toto) and Media Credentials (C2PA)}\label{structural-parallel-between-software-build-provenance-slsa-in-toto-and-media-credentials-c2pa}}

Section 6.4 notes that export-time provenance for code-rendered video is structurally isomorphic to build-time provenance in software supply chains, with one critical divergence at the trust anchor. Table D1 summarizes this correspondence.

\begin{longtable}[]{@{}
  >{\raggedright\arraybackslash}p{(\columnwidth - 6\tabcolsep) * \real{0.1635}}
  >{\raggedright\arraybackslash}p{(\columnwidth - 6\tabcolsep) * \real{0.2788}}
  >{\raggedright\arraybackslash}p{(\columnwidth - 6\tabcolsep) * \real{0.2788}}
  >{\raggedright\arraybackslash}p{(\columnwidth - 6\tabcolsep) * \real{0.2788}}@{}}
\caption{Structural mapping between software supply-chain attestations (SLSA / in-toto \cite{slsa_spec}), media provenance manifests (C2PA \cite{c2pa_spec}), and local code-rendered video pipelines.}\tabularnewline
\toprule\noalign{}
\begin{minipage}[b]{\linewidth}\raggedright
Abstraction
\end{minipage} & \begin{minipage}[b]{\linewidth}\raggedright
Software Supply Chain (SLSA / in-toto)
\end{minipage} & \begin{minipage}[b]{\linewidth}\raggedright
Media Content Credentials (C2PA v2.x)
\end{minipage} & \begin{minipage}[b]{\linewidth}\raggedright
Code-Rendered Video Mapping
\end{minipage} \\
\midrule\noalign{}
\endfirsthead
\toprule\noalign{}
\begin{minipage}[b]{\linewidth}\raggedright
Abstraction
\end{minipage} & \begin{minipage}[b]{\linewidth}\raggedright
Software Supply Chain (SLSA / in-toto)
\end{minipage} & \begin{minipage}[b]{\linewidth}\raggedright
Media Content Credentials (C2PA v2.x)
\end{minipage} & \begin{minipage}[b]{\linewidth}\raggedright
Code-Rendered Video Mapping
\end{minipage} \\
\midrule\noalign{}
\endhead
\bottomrule\noalign{}
\endlastfoot
\textbf{Output Artifact} & Compiled binary or container image (\texttt{subject}) & Exported MP4 / PNG with embedded \texttt{JUMBF} Manifest Store & Deterministically rendered video file \\
\textbf{Upstream Inputs} & \texttt{materials}: source commits, dependencies, build scripts & \texttt{ingredients}: upstream media, scripts, referenced assets & Rendering source script (\texttt{.py}/\texttt{.tsx}), prompt logs, font/SVG files \\
\textbf{Transformation} & Build steps: compiler version, CLI flags, environment & \texttt{c2pa.actions} + structured \texttt{softwareAgent} map & Deterministic renderer (Manim, Remotion, Blender, Pillow + FFmpeg) version \& flags \\
\textbf{Trust Anchor} & Isolated cloud CI/CD builder signing key (e.g., Sigstore / SLSA Build L2--L3) & Hardware camera enclave or cloud service X.509 / CAWG certificate & \textbf{Unresolved gap:} typically executed on an open local machine without hardware or build-service isolation (Section 7) \\
\end{longtable}

\end{document}